# Explainable Image and Weather Fusion with a Calibrated Agentic Verifier for Field Plant Disease Diagnosis

P.W.D.M.K. Thushari
*Faculty of Natural Sciences*
*The Open University of Sri Lanka*
Nawala, Sri Lanka
dilmimadumalka67@gmail.com

M.A. Fathima Azka
*Department of ICT*
*South Eastern University of Sri Lanka*
Oluvil, Sri Lanka
f.azka629@gmail.com

M.S. Suhail Razeeth
*Department of ICT*
*South Eastern University of Sri Lanka*
Oluvil, Sri Lanka
razeethsuhail@seu.ac.lk

Thilini Bhagya
*Geospatial and Computing Technologies*
*Lincoln University*
Lincoln, New Zealand
thilini.bhagya@lincoln.ac.nz

M.M. Mohamed Mufassirin
*Department of Computer Science*
*South Eastern University of Sri Lanka*
Sammanthurai, Sri Lanka
mufassirin@seu.ac.lk

***Abstract*—Deep learning models identify plant diseases accurately on laboratory images, but their accuracy falls on field photographs and their explanations are rarely tested. This study presents an explainable framework that fuses leaf images with weather context and verifies each diagnosis. PlantVillage and PlantDoc images were paired with real NASA POWER weather records under a controlled coupling strength. A sensor-guided gated multimodal fusion network (SG-GMF) was trained, and Grad-CAM, LayerCAM and SHAP explanations were scored with quantitative faithfulness metrics. A LangGraph agent used calibrated confidence and retrieved disease knowledge to accept or abstain. Laboratory accuracy reached 99.0% to 99.5%, but field accuracy after laboratory training was 27.1% to 42.4%. SG-GMF raised ConvNeXt field accuracy from 36.4% to 41.0%. Field calibration reduced calibration error from 0.35 to 0.07. Accepted diagnoses were 93% correct against 60% for abstained cases. Saliency leaf focus did not predict correctness, so reliable field diagnosis depends on calibrated abstention.**

## I. INTRODUCTION

Plant diseases remain a major cause of crop loss, and early diagnosis supports timely and targeted control [1]. Deep convolutional neural networks (CNNs) now classify leaf images with accuracies above 98% on curated benchmarks such as PlantVillage [2]. These results describe laboratory photographs with uniform backgrounds. Field images contain clutter, several leaves, variable light and mixed symptoms. Under these conditions accuracy falls sharply. Maize models trained on PlantVillage reached 94.1% on laboratory images but only 55.1% on field images [3]. A vision transformer with a mixture of experts trained on PlantVillage reached only 68% on PlantDoc [4]. A recent benchmark reported a loss of 67.7 percentage points under the same shift, while mean confidence stayed near 80% [5].

Two research directions aim to close this gap. The first fuses leaf images with environmental data from Internet of Things (IoT) sensors, because temperature, humidity and leaf wetness drive most fungal and bacterial epidemics [6], [7]. Fusion models report gains over image-only baselines. Public image datasets, however, contain no synchronized sensor records [2], [8]. Several studies therefore attach simulated or unrelated environmental values to benchmark images without controlling how informative these values are [9], [10]. The second direction adds explainable artificial intelligence (XAI). Grad-CAM, LIME and SHAP are now common in plant disease studies [11], [12], [13]. Their maps are usually judged by visual inspection alone. Evidence from medical imaging shows that saliency maps often fail localization and faithfulness tests [14], [15], [16].

A third trend connects classifiers with large language models (LLMs) and retrieval-augmented generation (RAG) to produce treatment advice [17], [18], [19], [20]. These systems usually pass the classifier output to the language model even when the classifier is likely to be wrong. Few of them check whether the generated advice is supported by the retrieved evidence [21]. Confidence scores are also unreliable under domain shift, and calibration fitted on source data does not transfer to new domains [5], [22].

This study addresses these gaps with an explainable and verifiable diagnosis framework. Its contributions are listed below.

1) A transparent pairing protocol links every PlantVillage and PlantDoc image to a real daily weather record from NASA POWER. A coupling parameter $\alpha$ controls how strongly the weather reflects the disease, so the value of environmental data is measured rather than assumed.

2) A sensor-guided gated multimodal fusion network (SG-GMF) lets weather features query the visual feature map, gates both modalities per feature, and remains usable when sensors are offline.

3) Visual and sensor explanations are evaluated quantitatively with a leaf-focus ratio, deletion and insertion curves, exact SHAP values, a modality Shapley value and a knowledge-alignment score.

4) A LangGraph agent accepts or abstains through a calibrated trust score, retrieves disease knowledge, and checks the grounding of LLM-generated advice.

5) An analysis of 26 trained models identifies which components improve field reliability and which do not.

## II. RELATED WORK

### *A. Laboratory-to-Field Generalization*

Cross-dataset studies consistently report large accuracy drops when models trained on PlantVillage are tested on field images [3], [4], [23], [24]. Gui et al. raised field accuracy from 41.8% to 72.0% with background replacement and related techniques [24].

### *B. Fusion of Images and Environmental Data*

Rice-Fusion combined agro-meteorological sensor readings with camera images and reached 95.31% accuracy, compared with 82.03% for a CNN alone [6]. Garg et al. fused leaf images with in-field temperature, humidity, soil moisture and leaf wetness for Jamun disease detection [7]. Nasir et al. applied SHAP and LIME to a multimodal tomato model [25]. Reanalysis weather data support disease forecasting [26], although NASA POWER humidity agrees less well with ground stations than temperature does [27].

### *C. Explanations, Calibration and Language-Model Advisory Systems*

Plant disease studies mostly use Grad-CAM, Grad-CAM++ and LIME as qualitative evidence [11], [12], [13]. Joy et al. measured only modest overlap between Grad-CAM maps and expert annotations [28]. In medical imaging, saliency maps failed sanity and localization checks [14], [15], [16]. Post-hoc calibration degrades under domain drift [22], while rejecting uncertain samples raises accuracy on shifted data [29], [30]. LLM systems for plant protection include chain-of-thought classifiers [17], RAG assistants [18], [19] and expert-LLM fusion [20]. Claim-level verification of generated answers, as proposed for medical RAG [31], is rare in agriculture. Trustworthy agricultural AI also requires transparency and human oversight [32].

## III. MATERIALS AND METHODS

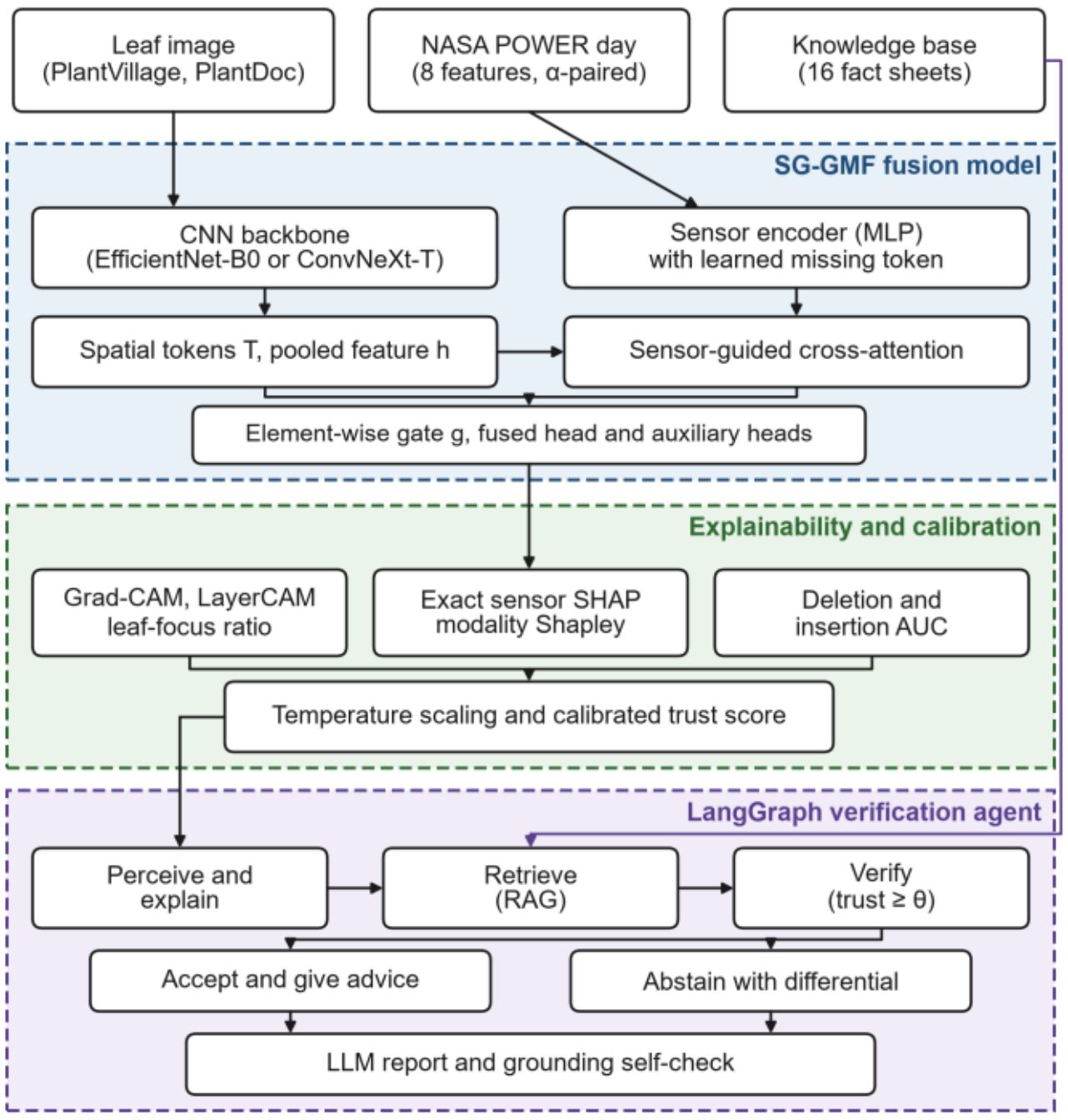

Fig. 1. Overview of the framework. Leaf images and paired NASA POWER weather records enter the SG-GMF fusion model. Saliency maps, SHAP values and calibrated confidence feed a LangGraph agent that either gives advice or abstains with a differential diagnosis.

### *A. Datasets and Label Space*

The 28 classes shared by PlantVillage and PlantDoc formed a common label space with 13 crops, 18 disease classes and 10 healthy classes. PlantVillage color images were capped at 800 per class, which gave 19,401 images. They were split in a stratified manner into 13,580 training, 2,910 validation and 2,911 test images. The segmented PlantVillage images provided exact leaf masks. PlantDoc field images were split into 1,991 training, 351 validation and 236 test images. Two training regimes were used. The laboratory regime used PlantVillage only. The mixed regime added the PlantDoc training split. The PlantDoc test split served as the field test set. A background-removed copy of the PlantVillage test set measured reliance on background cues. Fig. 1 summarizes the framework.

### *B. Real-Weather Sensor Contexts*

Neither dataset includes environmental measurements. Each image was therefore paired with a real daily NASA POWER record from 2015 to 2024. The records covered 11 agricultural sites in Sri Lanka, the United States, Spain and India. Growing-season days with a mean temperature of at least 8 °C were kept, which yielded 34,711 site-days. Five features came directly from daily values. These were air temperature (T2M), relative humidity (RH2M), wind speed (WS2M), seven-day rainfall (PRECTOTCORR) and root-zone soil wetness (GWETROOT). Illuminance was converted from shortwave radiation. Soil pH served as a distractor. Leaf wetness duration was estimated from hourly relative humidity with the threshold rule [26]

$$LWD_d = \sum_{h=1}^{24} \mathbb{1}[RH_{d,h} \geq 90\%] \tag{1}$$

where $RH_{d,h}$ is the relative humidity at hour $h$ of day $d$. Each disease class $c$ has an agronomic profile of favorable conditions with means $\mu_{c,k}$ and spreads $\sigma_{c,k}$ over its key variables $K_c$. A day $d$ receives the sampling weight

$$w_c(d) = exp\left(-\frac{\alpha}{2} \sum_{k \in K_c} \left(\frac{x_{d,k} - \mu_{c,k}}{\sigma_{c,k}}\right)^2\right) \tag{2}$$

where $x_{d,k}$ is the observed value and $\alpha \in \{0, 0.25, 0.5, 0.75, 1\}$ is the coupling strength. With $\alpha = 0$ every day is equally likely, so the weather carries no label information. Healthy classes and mosaic virus always received a uniformly sampled day, as did 15% of disease images to mimic atypical weather. Training images drew days from 2015 to 2021, validation images from 2022 and test images from 2023 and 2024. No day was therefore shared between training and testing. Gaussian measurement noise was added to every feature. Soil pH has no NASA POWER counterpart and was sampled at random as a distractor. A random forest trained on the sensors alone reached 3.8% field accuracy at $\alpha = 0$, close to the 3.6% chance level, and 15.3% at $\alpha = 1$. The weather was therefore informative but could not solve the task alone.

### *C. Sensor-Guided Gated Multimodal Fusion*

A CNN backbone, EfficientNet-B0 or ConvNeXt-Tiny [33], maps an image to spatial tokens $T$ and a pooled feature $h$. The standardized sensor vector $s$ passes through a two-layer perceptron $\varphi_s$. A presence flag $p$ replaces missing sensors with a learned token $m$

$$e = p\,\varphi_s(s) + (1 - p)\,m \tag{3}$$

The sensor embedding then queries the visual tokens through cross-attention, which lets the weather indicate where the image should be examined

$$c = softmax\left(\frac{(eW_Q)(TW_K)^\top}{\sqrt{d}}\right)TW_V \tag{4}$$

The context c is added to h and normalized. An element-wise gate g then mixes visual and sensor evidence

$$\begin{gathered} z = g \odot h + (1 - g) \odot e \\ g = \sigma\left(W_g[h, e]\right) \end{gathered} \tag{5}$$

The gate is fixed to one when sensors are missing, so the model falls back to the image path. Its mean value measures how strongly a decision relies on the image. Auxiliary image and sensor heads provide deep supervision and a second opinion for the agent. The training loss is

$$\mathcal{L} = CE(\hat{y}, y) + \lambda[CE(\hat{y}_I, y) + CE(\hat{y}_S, y)] \tag{6}$$

with $\lambda = 0.3$ and label smoothing of 0.1. Sensors were dropped for 25% of training samples to simulate offline nodes. Image-only, concatenation, late fusion and FiLM models served as baselines.

## D. *Quantitative Explanation Analysis*

Grad-CAM and LayerCAM [34] maps were computed on the final feature map of EfficientNet-B0. For ConvNeXt the third stage was used, because final-stage maps collapsed onto image corners. The leaf-focus ratio (LFR) measures the share of saliency mass S that falls on the leaf mask M

$$LFR = \frac{\sum_u M_u S_u}{\sum_u S_u} \tag{7}$$

A uniform map yields an LFR equal to the leaf area. PlantVillage masks were exact, while PlantDoc used an excess-green vegetation proxy. Faithfulness was measured with deletion and insertion curves. The pixels were blurred or restored in saliency order over $K = 10$ steps, and the area under the class-probability curve was computed with the trapezoidal rule

$$AUC_{del} = \frac{1}{K}\sum_{k=1}^{K}\frac{p_{k-1} + p_k}{2} \tag{8}$$

where $p_k$ is the predicted-class probability after the k most salient tenths of the image are blurred. The insertion score $AUC_{ins}$ is computed in the same way while pixels are restored to a blurred image. Both scores were compared with a random pixel ordering

$$\begin{aligned} \Delta_{del} &= AUC_{del}^{rand} - AUC_{del} \\ \Delta_{ins} &= AUC_{ins} - AUC_{ins}^{rand} \end{aligned} \tag{9}$$

so that positive gains indicate faithful maps. For the eight sensors F, exact Shapley values were computed with the image held fixed

$$\phi_j = \sum_{A \subseteq F \setminus \{j\}} \frac{|A|!\,(|F| - |A| - 1)!}{|F|!}\left[f(A \cup \{j\}) - f(A)\right] \tag{10}$$

where f(A) is the predicted-class probability when only the features in A take their observed values. A two-player modality Shapley value measures the share of the decision due to weather

$$\phi_{IoT} = \frac{1}{2}[(v_{IS} - v_I) + (v_S - v_\emptyset)] \tag{11}$$

where v is the predicted-class probability with the image I, the sensors S, both or neither present. The knowledge-alignment score (KAS) compares the attributions with the agronomic profiles

$$KAS = \frac{1}{|C|}\sum_{c \in C} r_s\left(\bar{\phi}_c, \delta_c\right),\ \delta_{c,k} = \frac{|\mu_{c,k} - \mu_{0,k}|}{\sigma_{0,k}} \tag{12}$$

where $r_s$ is the Spearman correlation, $\bar{\phi}_c$ holds the mean absolute SHAP value of each feature over correct predictions of class c, and $\mu_0$ and $\sigma_0$ describe the generic profile.

## E. *Calibration*

Temperature scaling divides the logits z by a scalar T before the softmax

$$\hat{p}_k = \frac{exp\left(\frac{z_k}{T}\right)}{\sum_j exp\left(\frac{z_j}{T}\right)} \tag{13}$$

The temperature minimizes the negative log-likelihood on a held-out labeled set

$$T^* = argmin_{T>0} - \frac{1}{n}\sum_{i=1}^{n} log\ \hat{p}_{y_i}(T) \tag{14}$$

Calibration was measured with the expected calibration error over 15 confidence bins

$$ECE = \sum_b \frac{|B_b|}{n}|acc(B_b) - conf(B_b)| \tag{15}$$

A source temperature was fitted on the validation split of the training domain. A field temperature was fitted on the PlantDoc validation split, which represents a small labeled field sample.

## F. *Verification Agent*

The agent was implemented in LangGraph with nodes for perception and explanation, retrieval, verification, advice or differential diagnosis, report writing and a grounding self-check. Its visual trust score combines the calibrated maximum probability $p_{max}$, the agreement a between the fused and image-only heads, and the leaf focus

$$\tau_V = p_{max}(½ + ½a)(½ + ½LFR) \tag{16}$$

The branch agreement and the weather plausibility of the predicted class $\hat{c}$ are

$$a = \mathbb{1}[argmax\ \hat{y}_I = argmax\ \hat{y}] \tag{17}$$

$$\rho = \frac{1}{|K_{\hat{c}}|}\sum_{k \in K_{\hat{c}}} \mathbb{1}\left[|x_k - \mu_{\hat{c},k}| \leq 1.5\sigma_{\hat{c},k}\right] \tag{18}$$

A full trust score adds the weather check

$$\tau_F = \tau_V(½ + ½\rho) \tag{19}$$

The acceptance threshold was calibrated on the PlantDoc validation split for a target coverage $\kappa = 0.5$

$$\theta = Q_{1-\kappa}(\tau^{val}) \tag{20}$$

where Q is the empirical quantile. Selective performance was summarized by the area under the risk-coverage curve

$$AURC = \frac{1}{n}\sum_{k=1}^{n} r\left(\frac{k}{n}\right) \tag{21}$$

where $r(k/n)$ is the error rate of the k most trusted predictions. Retrieval used MiniLM sentence embeddings over a knowledge base of 16 fact sheets written by the authors. Fifteen sheets cover the 18 disease classes, because bacterial spot, early blight and late blight each share one sheet across two crops. They describe apple scab, cedar apple rust, gray leaf spot, common rust, northern leaf blight, black rot, bacterial spot, early blight, late blight, powdery mildew, leaf mold, Septoria leaf spot, two-spotted spider mite, tomato yellow leaf curl virus and tomato mosaic virus. The sixteenth sheet covers the 10 healthy classes. Each disease sheet has sections on the pathogen, symptoms, favorable conditions, look-alike disorders, management and referral to experts. The pathogen, symptom and favorable-condition statements follow the CABI Compendium datasheets of the corresponding pathogens [35]–[49]. Reports were written by gpt-oss-120b at a temperature of 0.2. A report sentence s was counted as grounded when its maximum cosine similarity to the retrieved snippets or the evidence block R reached 0.5

$$G = \frac{1}{|\mathcal{S}|}\sum_{s \in \mathcal{S}} \mathbb{1}[max_{r \in R}\, cos(e_s, e_r) \geq 0.5] \tag{22}$$

Reports with G below 0.6 were rewritten at most twice.

### *G. Implementation and Statistics*

Models were implemented in PyTorch with ImageNet-pretrained backbones and 224 × 224 inputs. Training used AdamW with a learning rate of $3 \times 10^{-4}$ and a backbone rate of 0.3 times this value. Weight decay was 0.05 with cosine scheduling. Each model was trained for ten epochs with mixed precision on an NVIDIA T4 GPU. The checkpoint with the best validation macro-F1 was kept. The main image-only and SG-GMF configurations were trained with three seeds. Paired accuracy differences were tested with McNemar tests, paired saliency differences with Wilcoxon tests, and AURC differences with 2,000 paired bootstrap resamples.

## IV. Results

### *A. Laboratory and Field Accuracy*

Table I reports accuracy for all model groups. Laboratory accuracy lay between 99.0% and 99.5% for all models, yet field accuracy ranged from 27.1% to 42.4% under laboratory-only training. Adding PlantDoc training images raised field accuracy to 65.3%, which was the largest single improvement. ConvNeXt-Tiny outperformed EfficientNet-B0 by 7.0 points on field images. SG-GMF with ConvNeXt improved field accuracy from 36.4% to 41.0%. The gain was positive for all three seeds and significant for two (McNemar $p = 0.047$ and $p = 0.024$, third seed $p = 0.377$). With EfficientNet at $\alpha = 0.5$ the difference was not significant (p between 0.20 and 0.39). Removing the background reduced laboratory accuracy to between 70% and 90%, which confirms partial reliance on background cues.

TABLE I. Classification Accuracy (%)

| Model | Lab | No bg. | Field | Field F1 | Field, no IoT |
| --- | --- | --- | --- | --- | --- |
| *EfficientNet-B0, laboratory training* | | | | | |
| Image only (3 seeds) | 99.0±0.1 | 77.3±3.0 | 29.4±1.1 | 24.6±0.5 | n/a |
| Concatenation | 99.0 | 72.9 | 27.1 | 22.6 | 27.1 |
| Late fusion | 99.2 | 78.5 | 30.9 | **26.8** | 27.1 |
| FiLM | **99.3** | 75.8 | 29.7 | 24.4 | **29.7** |
| SG-GMF (3 seeds) | 99.2±0.1 | 78.4±2.3 | 28.4±2.2 | 24.6±2.0 | 28.4±1.5 |
| SG-GMF, $\alpha = 1$ | 99.2 | **82.4** | **31.8** | 26.3 | 27.5 |
| *ConvNeXt-Tiny, laboratory training* | | | | | |
| Image only (3 seeds) | 99.4±0.0 | 87.0±3.1 | 36.4±1.9 | 33.7±0.9 | n/a |
| SG-GMF (3 seeds) | **99.5±0.1** | **88.0±2.3** | **41.0±3.6** | **37.3±3.0** | 40.3±3.0 |
| *EfficientNet-B0, laboratory and field training* | | | | | |
| Image only | 99.0 | **83.6** | **65.3** | **63.5** | n/a |
| SG-GMF | **99.1** | 82.2 | 64.0 | 62.9 | 63.6 |

Fusion models use $\alpha = 0.5$ unless stated. No bg. denotes the PlantVillage test set with the background removed. Values with ± are means and standard deviations over three seeds. Bold marks the best value in each column within each training group.

Many field errors assigned the correct disease to the wrong crop. At the disease level SG-GMF was more accurate than the image-only model in every pair, for example 62.7% against 56.4% with ConvNeXt and 76.7% against 75.0% with mixed training. At the crop level the mixed-training SG-GMF was less accurate, 78.4% against 81.8%. Weather therefore informs which disease is present but not which crop is shown.

### *B. Effect of Sensor Informativeness*

Fig. 2 shows how the coupling strength $\alpha$ changes the value of weather data on background-removed images. For the concatenation model the accuracy drop caused by removing the sensors rose steadily from 0.1 points at $\alpha = 0$ to 2.9 points at $\alpha = 1$. The near-zero drop at $\alpha = 0$ confirms that the pairing protocol does not leak labels. SG-GMF showed larger drops, from 3.6 to 7.4 points. Its drop at $\alpha = 0$ reflects the switch to the image-only path, so the informative contribution was about 2 to 4 points. At $\alpha = 1$ SG-GMF exceeded the image-only model on background-removed images (82.4% against 80.4%, McNemar $p = 0.001$). The mean gate value fell from 0.913 at $\alpha = 0$ to 0.873 at $\alpha = 1$, so the model relied more on weather as the weather became more informative. Removing the sensors changed laboratory accuracy by less than 0.5 points, also for a model trained without modality dropout (99.1%). Robustness to offline sensors therefore follows from the gating design.

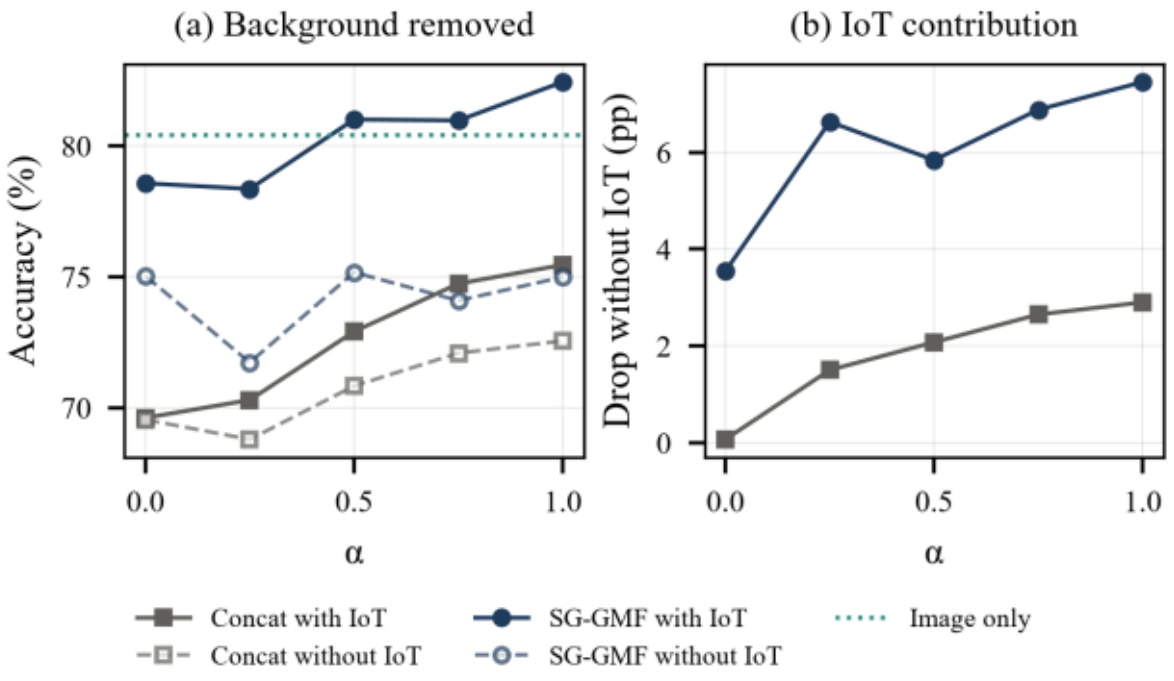

Fig. 2. Effect of the coupling strength $\alpha$ on background-removed laboratory images. (a) Accuracy with and without sensor input. (b) Accuracy lost when sensors are removed, which measures the informative contribution of weather data.

### *C. Calibration Under Domain Shift*

Table II compares calibration on field images. The source temperatures were below one (0.54 to 0.74), because label smoothing makes models slightly underconfident on laboratory data. Applying them to field images increased the calibration error in every case, for example from 0.087 to 0.348 for the EfficientNet image model. The field temperatures were above one for all laboratory-trained models (1.31 to 1.85). They reduced the field calibration error of all laboratory-trained models to between 0.061 and 0.089. A small labeled field sample was therefore sufficient to correct overconfidence, while laboratory calibration made it worse.

TABLE II. CALIBRATION ON FIELD IMAGES

| Model | T src | T field | ECE raw | ECE src | ECE field |
| --- | --- | --- | --- | --- | --- |
| EfficientNet image | 0.54 | 1.31 | 0.087 | 0.348 | 0.077 |
| EfficientNet SG-GMF | 0.61 | 1.81 | 0.309 | 0.512 | 0.089 |
| ConvNeXt image | 0.59 | 1.85 | 0.348 | 0.528 | 0.068 |
| ConvNeXt SG-GMF | 0.61 | 1.85 | 0.380 | 0.522 | 0.061 |
| Mixed image | 0.66 | 0.86 | **0.053** | **0.115** | **0.059** |
| Mixed SG-GMF | 0.74 | 1.01 | 0.098 | 0.187 | 0.092 |

Values are means over three seeds where available. Mixed denotes EfficientNet-B0 trained on laboratory and field images. T src and T field are the source and field temperatures. Bold marks the lowest calibration error in each column.

## *D. Visual Explanations*

Table III summarizes the saliency analysis on 300 laboratory and 236 field images. Fig. 3 shows examples. With LayerCAM, EfficientNet leaf focus fell from 0.865 to 0.684 for the image-only model and from 0.912 to 0.747 for SG-GMF between laboratory and field images. The largest drop occurred for the ConvNeXt image-only model with Grad-CAM, from 0.776 to 0.589. Attention therefore tended to move away from the leaf under domain shift. The effect was not uniform, however. Leaf focus rose with LayerCAM for both ConvNeXt models and with Grad-CAM for the EfficientNet image-only model, and the field masks were only approximate. For EfficientNet, SG-GMF focused more on the leaf than the image-only model with LayerCAM (0.912 against 0.865 in the laboratory and 0.747 against 0.684 in the field, Wilcoxon $p < 0.0001$). For ConvNeXt the effect depended on the method. LayerCAM favored SG-GMF in the laboratory (0.653 against 0.613, $p < 0.0001$), whereas Grad-CAM favored the image-only model (0.776 against 0.619). LayerCAM produced positive deletion and insertion gains for every model. Plain Grad-CAM failed the deletion test for the EfficientNet image model in the laboratory. Field examples also revealed stock-photo watermarks and collages in PlantDoc, which attracted part of the saliency.

TABLE III. LEAF FOCUS AND FAITHFULNESS OF SALIENCY MAPS

| Model and method | LFR lab | LFR field | Del. gain lab | Del. gain field | Ins. gain field |
| --- | --- | --- | --- | --- | --- |
| Random map | 0.463 | 0.522 | 0 | 0 | 0 |
| *EfficientNet-B0* | | | | | |
| Image, Grad-CAM | 0.572 | 0.666 | −0.085 | 0.040 | 0.184 |
| Image, LayerCAM | 0.865 | 0.684 | 0.137 | 0.031 | 0.128 |
| SG-GMF, Grad-CAM | 0.689 | 0.673 | 0.009 | 0.038 | **0.293** |
| SG-GMF, LayerCAM | **0.912** | **0.747** | **0.185** | **0.046** | 0.248 |
| SG-GMF, attention | 0.753 | 0.697 | 0.033 | −0.015 | 0.196 |
| *ConvNeXt-Tiny* | | | | | |
| Image, Grad-CAM | **0.776** | 0.589 | **0.039** | 0.081 | **0.261** |
| Image, LayerCAM | 0.613 | 0.660 | 0.038 | 0.011 | 0.127 |
| SG-GMF, Grad-CAM | 0.619 | 0.561 | 0.009 | **0.082** | 0.211 |
| SG-GMF, LayerCAM | 0.653 | **0.673** | 0.036 | 0.026 | 0.144 |

Deletion gain is the random deletion AUC minus the method deletion AUC. Insertion gain is the method insertion AUC minus the random insertion AUC. Positive gains indicate faithful maps. Bold marks the best value in each column for each backbone, excluding the random map.

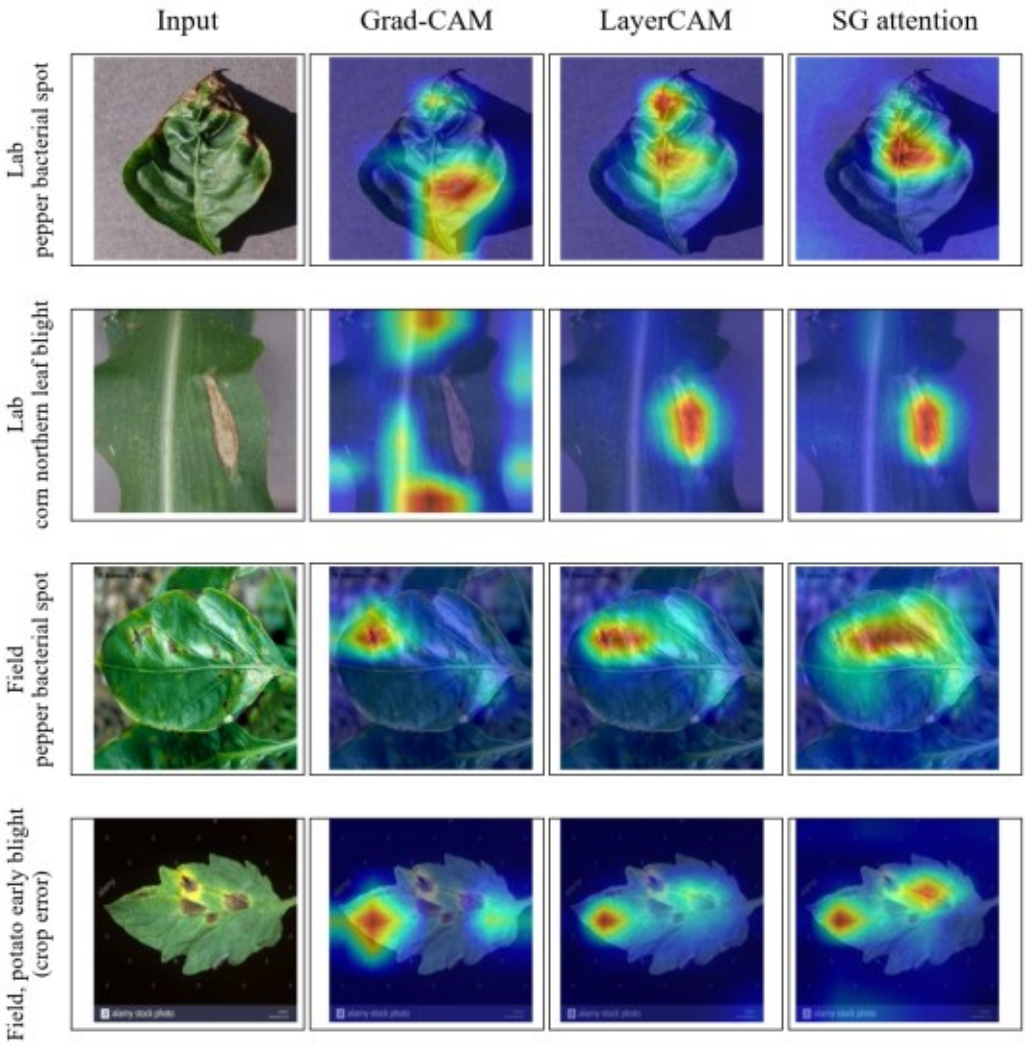

Fig. 3. Saliency maps of SG-GMF (EfficientNet-B0). The first two rows show laboratory images and the last two show PlantDoc field images. The last row is a stock photograph that was assigned the correct disease but the wrong crop.

## *E. Sensor Attributions*

Fig. 4 shows the SHAP values of SG-GMF at $\alpha = 1$. Leaf wetness, temperature, rainfall and light were the most influential variables, which agrees with the disease profiles. The distractor soil pH received 4.2% of the attribution mass against 12.5% for an even split. The knowledge-alignment score on laboratory images rose from 0.26 at $\alpha = 0.25$ to 0.40 at $\alpha = 1$. The modality Shapley value attributed only 1.3% of laboratory decisions to weather, but 7.4%, 8.3% and 10.0% of field decisions at $\alpha = 0.25$, 0.5 and 1. Incorrect field predictions relied more on weather than correct ones (10.7% against 8.3% at $\alpha = 1$). These alignments are partly built into the pairing protocol, so they validate the model and the explainer rather than reveal new disease biology.

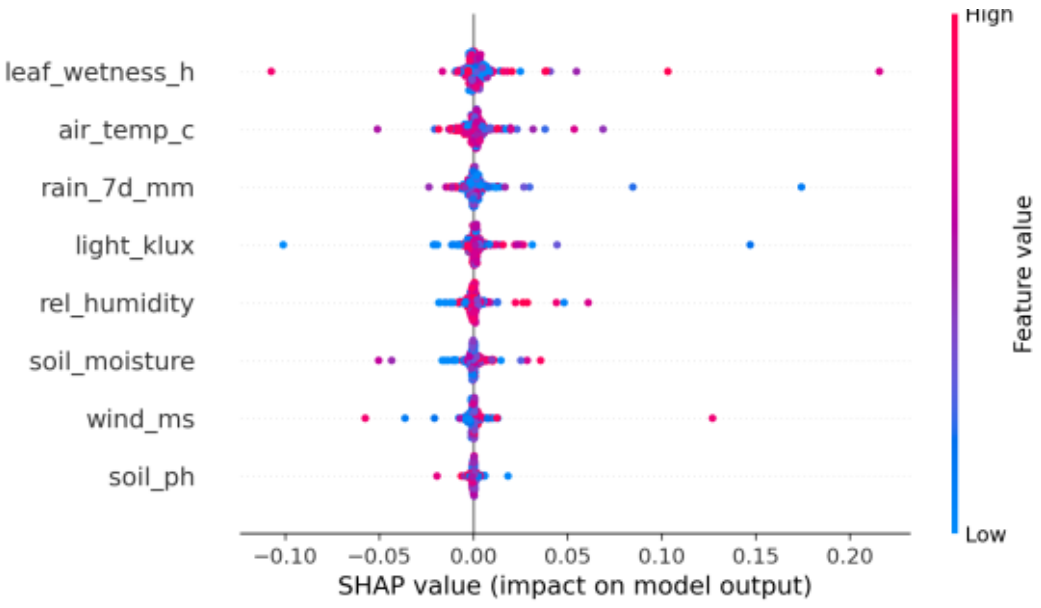

Fig. 4. SHAP values of the eight sensor features for SG-GMF at $\alpha = 1$ on laboratory test images. Each point is one image, and color encodes the feature value.

## *F. Agent Verification*

Table IV reports selective prediction on field images. The calibrated threshold separated reliable from unreliable predictions in every model. For the mixed-training SG-GMF, accepted predictions were 83.5% correct and rejected predictions 41.3% correct. The visual trust score did not improve on confidence alone, and every confidence interval included zero. Leaf focus was not a correctness signal. For ConvNeXt SG-GMF the mean leaf focus was 0.552 for correct and 0.568 for wrong predictions. Branch agreement was more informative, with 90.7% agreement for correct and 65.9% for wrong predictions under mixed training. The full trust score with weather plausibility reduced AURC in four of five models. The reduction was significant only for the EfficientNet image model, and this score is partly circular by construction.

TABLE IV. Selective Prediction on Field Images

| Model | Acc. | AURC conf. | Δ visual trust | Δ full trust | Acc. kept / rejected |
|---|---|---|---|---|---|
| EfficientNet image | 29.2 | 0.571 | −0.007 | −0.031* | 40.8 / 15.1 |
| EfficientNet SG-GMF | 27.1 | 0.555 | **−0.009** | −0.031 | 40.3 / 9.8 |
| ConvNeXt image | 36.9 | 0.494 | −0.001 | **−0.042** | 47.1 / 22.4 |
| ConvNeXt SG-GMF | 42.4 | 0.536 | 0.018 | −0.028 | 51.8 / 28.4 |
| Mixed SG-GMF | **64.0** | **0.191** | 0.023 | 0.011 | 83.5 / 41.3 |

Δ is the AURC difference from confidence alone. Negative values favor the trust score. An asterisk marks a 95% bootstrap interval that excludes zero. The last column uses the calibrated confidence threshold at 50% target coverage. Bold marks the highest accuracy, the lowest AURC and the most negative Δ.

The end-to-end test ran the complete agent with the mixed-training SG-GMF (EfficientNet-B0, $\alpha = 0.5$) on 30 field images. These images were drawn at random with a fixed seed from the 236-image PlantDoc test split, so they form a subset of the field test set. None of them was used for training or for threshold calibration, which used the PlantDoc validation split. The agent accepted 50% of the cases. Accepted diagnoses were 93.3% correct against 60.0% for abstained cases. All 30 reports were generated by the language model, with a mean grounding score of 0.61 and 0.4 rewrites per report. Weather-based retrieval placed the true disease sheet among the top three for 84.6% of field cases, against 76.6% for random ranking. Fig. 5 shows the interface. In this example the agent detected low confidence, abstained, listed alternative diagnoses and recommended a new photograph.

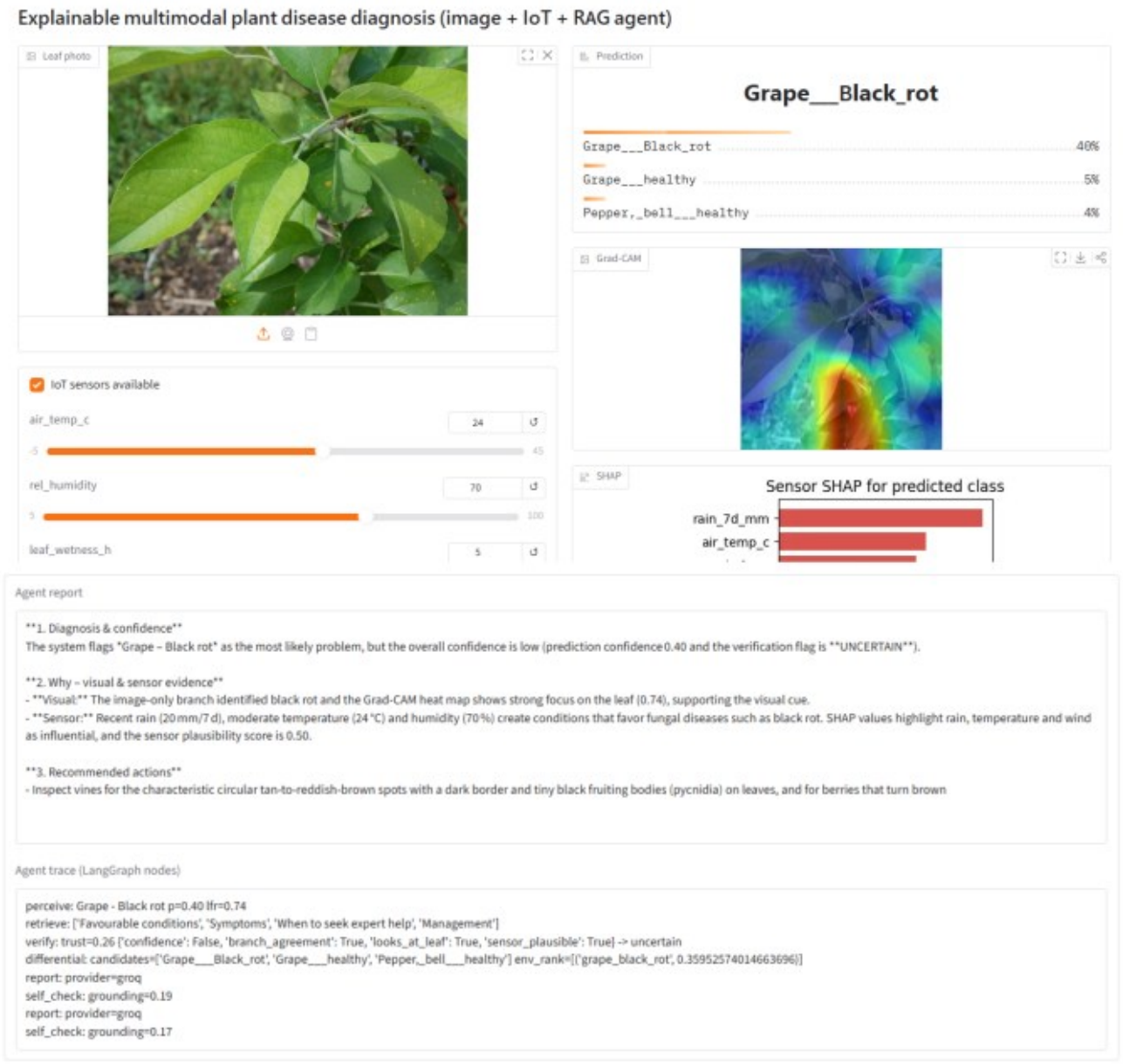

Fig. 5. Interactive interface. The upper part shows the prediction, the Grad-CAM map and the sensor SHAP values. The lower part shows the generated report and the trace of the LangGraph nodes for an uncertain case.

## V. Discussion

Four conclusions follow. First, the laboratory-to-field gap dominates every other effect. Field training data and a stronger backbone improved field accuracy far more than weather fusion. Second, weather data are useful but modest. They help most when the image is degraded and mainly improve disease identification rather than crop identification. Claims of large fusion gains should therefore be checked against the informativeness of the environmental data. Third, explanations must be measured. Saliency methods disagreed with each other, one method failed a faithfulness test, and the backbone changed the conclusion. Fourth, explanations did not act as correctness signals. Calibrated confidence and branch agreement drove reliable abstention, which agrees with selective prediction studies in medical imaging [29], [30]. Saliency maps and SHAP values remain valuable for transparency toward farmers and experts [32], but they should not be used to verify a diagnosis.

Several limitations apply. The weather records are real, but their link to each image was constructed from disease profiles. The study is therefore a controlled semi-synthetic analysis and not a field validation of IoT sensing. NASA POWER humidity has known biases relative to ground stations [27]. The PlantDoc test set contains only 236 images, so differences of a few points are uncertain. The grounding score uses sentence similarity and may miss factual errors, which motivates claim-level checks [31].

## VI. Comparison With Existing Studies

Table V compares the framework with closely related studies. No compared study combines environmental data, quantitative explanation analysis, calibration under domain shift, abstention and grounded LLM advice with a field test.

TABLE V. Comparison With Related Studies

| Study | C1 | C2 | C3 | C4 | C5 | C6 | C7 | C8 | C9 |
|---|---|---|---|---|---|---|---|---|---|
| Patil and Kumar [6] | ✓ | ✓ | ✗ | ✗ | ✗ | ✗ | ✗ | ✗ | ✓ |
| Garg et al. [7] | ✓ | ✓ | ✗ | ✗ | ✗ | ✗ | ✗ | ✗ | ✓ |
| Nasir et al. [25] | ✓ | ✓ | ✓ | ✗ | ✗ | ✗ | ✗ | ✗ | ✗ |
| Tushar and Kumar [9] | ✓ | ✓ | ✗ | ✗ | ✗ | ✗ | ✗ | ✗ | ✗ |
| Pan et al. [17] | ✗ | ✗ | ✗ | ✗ | ✗ | ✗ | ✓ | ✗ | ✗ |
| Mondal et al. [18] | ✓ | ✗ | ✗ | ✗ | ✗ | ✗ | ✓ | ✗ | ✗ |
| Kandamali et al. [19] | ✗ | ✓ | ✗ | ✗ | ✗ | ✗ | ✓ | ✗ | ✗ |
| Sapkota et al. [20] | ✓ | ✓ | ✗ | ✗ | ✗ | ✗ | ✓ | ✗ | ✓ |
| Xiang et al. [5] | ✓ | ✗ | ✓ | ✗ | ✓ | ✓ | ✗ | ✗ | ✓ |
| **This study (SG-GMF)** | ✓ | ✓ | ✓ | ✓ | ✓ | ✓ | ✓ | ✓ | ✓ |

C1 image classifier, C2 environmental data, C3 saliency or SHAP explanation, C4 quantitative explanation evaluation, C5 calibration under domain shift, C6 abstention, C7 LLM or RAG advice, C8 grounding check of advice, C9 field-image evaluation. SG-GMF denotes the proposed sensor-guided gated multimodal fusion network.

## VII. Conclusion

This study presented an explainable multimodal framework for plant disease diagnosis with a calibrated verification agent. The SG-GMF network used the weather to guide visual attention and remained robust when sensors were missing. Laboratory accuracy lay between 99.0% and 99.5%, while field accuracy under laboratory-only training fell to between 27.1% and 42.4%. Training with field images was the most effective remedy. Weather data gave modest gains that grew with their informativeness and helped mainly with disease identification. Field-calibrated temperature scaling corrected overconfidence, whereas laboratory calibration worsened it. Saliency and SHAP explanations were measurable and partly faithful, but they did not identify wrong predictions. The agent achieved reliable abstention through calibrated confidence and branch agreement, and it produced grounded advice for farmers. Future work will validate the framework with paired field sensors and expert assessment.